\documentclass[11pt]{article}

\usepackage[final,nohyperref]{acl}

\usepackage{latexsym}
\usepackage[T2A,T1]{fontenc}
\usepackage[utf8]{inputenc}
\usepackage{times}
\usepackage{inconsolata}

\DeclareUnicodeCharacter{04E2}{\={\CYRI}}
\DeclareUnicodeCharacter{04E3}{\={\cyri}}
\DeclareUnicodeCharacter{04EE}{\={\CYRU}}
\DeclareUnicodeCharacter{04EF}{\={\cyru}}
\usepackage{microtype}
\usepackage{graphicx}
\usepackage{booktabs}
\usepackage{enumitem}
\setlist{nosep,leftmargin=*}

\newcommand{\BaseBelUzRten}{77.4}
\newcommand{\BaseBelUzRone}{59.7}
\newcommand{\BaseBelUzLo}{74.7}
\newcommand{\BaseBelUzHi}{80.1}

\newcommand{\BaseWikiUzRten}{91.4}
\newcommand{\BaseWikiUzRone}{75.6}
\newcommand{\BaseWikiUzLo}{88.8}
\newcommand{\BaseWikiUzHi}{94.0}

\newcommand{\BaseTitleUzRten}{96.4}
\newcommand{\BaseTitleUzRone}{88.6}
\newcommand{\BaseTitleUzLo}{94.6}
\newcommand{\BaseTitleUzHi}{98.0}

\newcommand{\BaseBelKkRone}{60.8}

\newcommand{\BaseBelKyRone}{59.8}

\newcommand{\BaseBelTgRone}{51.7}

\newcommand{\BaseLawRten}{49.3}

\newcommand{\BaseRuRten}{98.6}
\newcommand{\BaseRuRone}{91.2}
\newcommand{\BaseRuLo}{97.7}
\newcommand{\BaseRuHi}{99.3}

\newcommand{\BaseEnRten}{99.2}
\newcommand{\BaseEnRone}{93.2}
\newcommand{\BaseEnLo}{98.7}
\newcommand{\BaseEnHi}{99.8}

\newcommand{\FtBelUzRten}{90.2}
\newcommand{\FtBelUzRone}{74.7}
\newcommand{\FtBelUzLo}{88.2}
\newcommand{\FtBelUzHi}{92.3}

\newcommand{\FtWikiUzRten}{97.8}
\newcommand{\FtWikiUzRone}{89.0}
\newcommand{\FtWikiUzLo}{96.4}
\newcommand{\FtWikiUzHi}{99.0}

\newcommand{\FtTitleUzRten}{99.0}
\newcommand{\FtTitleUzRone}{96.4}
\newcommand{\FtTitleUzLo}{98.0}
\newcommand{\FtTitleUzHi}{99.8}

\newcommand{\FtBelKkRone}{66.2}

\newcommand{\FtBelKyRone}{65.4}

\newcommand{\FtBelTgRone}{52.2}

\newcommand{\FtLawRten}{59.6}

\newcommand{\FtRuRten}{97.1}
\newcommand{\FtRuRone}{88.2}
\newcommand{\FtRuLo}{95.8}
\newcommand{\FtRuHi}{98.1}

\newcommand{\FtEnRten}{97.8}
\newcommand{\FtEnRone}{91.0}
\newcommand{\FtEnLo}{96.8}
\newcommand{\FtEnHi}{98.7}

\newcommand{\KkBelUzRone}{67.0}

\newcommand{\KkBelKkRone}{78.0}

\newcommand{\KkBelKyRone}{66.4}

\newcommand{\KkBelTgRone}{50.4}

\newcommand{\KkLawRten}{53.7}

\newcommand{\TgBelUzRone}{68.9}

\newcommand{\TgBelKkRone}{64.4}

\newcommand{\TgBelKyRone}{65.7}

\newcommand{\TgBelTgRone}{76.6}

\newcommand{\TgLawRten}{92.4}

\newcommand{\CaBelUzRten}{91.9}
\newcommand{\CaBelUzRone}{75.8}

\newcommand{\CaWikiUzRten}{97.2}
\newcommand{\CaWikiUzRone}{88.2}

\newcommand{\CaTitleUzRten}{98.8}
\newcommand{\CaTitleUzRone}{95.8}

\newcommand{\EfiveBelUzRten}{96.2}
\newcommand{\EfiveBelUzRone}{86.0}

\newcommand{\EfiveWikiUzRten}{97.8}
\newcommand{\EfiveWikiUzRone}{89.6}

\newcommand{\EfiveTitleUzRten}{98.8}
\newcommand{\EfiveTitleUzRone}{96.6}

\newcommand{\BgeBelUzRten}{96.3}
\newcommand{\BgeBelUzRone}{85.0}

\newcommand{\FtVsBaseBelUzRten}{+12.8}

\newcommand{\FtVsBaseBelUzRone}{+15.0}
\newcommand{\FtVsBaseBelUzRoneAbs}{15.0}
\newcommand{\FtVsBaseBelUzOverlap}{do not overlap}

\newcommand{\FtVsEfiveBelUzRoneAbs}{11.3}

\newcommand{\EfiveVsBaseBelUzRoneAbs}{26.3}

\newcommand{\FtVsBaseWikiUzRten}{+6.4}

\newcommand{\FtVsBaseWikiUzRone}{+13.4}

\newcommand{\FtVsEfiveWikiUzOverlap}{overlap}

\newcommand{\FtVsBaseTitleUzRten}{+2.6}

\newcommand{\FtVsBaseTitleUzRone}{+7.8}

\newcommand{\FtVsBaseBelKkOverlap}{do not overlap}

\newcommand{\FtVsBaseRuRten}{-1.5}

\newcommand{\FtVsBaseRuRone}{-3.0}
\newcommand{\FtVsBaseRuRoneAbs}{3.0}
\newcommand{\FtVsBaseRuOverlap}{overlap}

\newcommand{\FtVsBaseEnRten}{-1.4}

\newcommand{\FtVsBaseEnRone}{-2.2}
\newcommand{\FtVsBaseEnRoneAbs}{2.2}
\newcommand{\FtVsBaseEnOverlap}{overlap}

\newcommand{\GapBestRone}{11.3}
\newcommand{\GapMinRone}{10.3}
\newcommand{\MtebBaseBelUzRone}{59.1}

\newcommand{\MtebEfiveBelUzRone}{86.3}

\newcommand{\MtebBgeBelUzRone}{84.9}

\newcommand{\MtebMaxDiff}{0.6}
\newcommand{\FertUz}{2.83}

\newcommand{\FertRu}{1.87}
\newcommand{\FertEn}{1.23}
\newcommand{\NBelUzQ}{900}
\newcommand{\NBelUzCorpus}{488}
\newcommand{\NRuQ}{900}

\newcommand{\NEnQ}{900}

\newcommand{\NWikiUzQ}{500}
\newcommand{\NWikiUzCorpus}{30,000}
\newcommand{\NTitleUzQ}{500}
\newcommand{\NTitleUzCorpus}{30,000}

\newcommand{\NWikiUzLat}{499}
\newcommand{\NPoolCyr}{432,983}
\newcommand{\NPoolLat}{364,023}
\newcommand{\NPoolTotal}{797,006}
\newcommand{\NPoolEnc}{32,062}
\newcommand{\NPoolWiki}{202,304}
\newcommand{\NPoolNews}{290,256}
\newcommand{\NPoolBooks}{272,384}
\newcommand{\PctPoolCyr}{54}
\newcommand{\NUzGrounded}{179,142}
\newcommand{\NUzDropHeld}{7,612}
\newcommand{\NUzDropDup}{5}
\newcommand{\NUzPool}{171,525}
\newcommand{\NUzUniqPos}{89,370}
\newcommand{\SetsMatch}{identical}
\newcommand{\NSetUz}{171,525}
\newcommand{\NSetTitle}{10,000}
\newcommand{\NSetReplayEn}{24,993}
\newcommand{\NSetReplayRu}{17,255}
\newcommand{\NSetTotal}{223,773}
\newcommand{\NSetReplay}{42,248}
\newcommand{\PctReplay}{19}
\newcommand{\PctTitle}{4}
\newcommand{\NWithNeg}{176,961}
\newcommand{\PctWithNeg}{97}
\newcommand{\Steps}{441}
\newcommand{\TrainLr}{$2\times10^{-5}$}

\newcommand{\LossFirst}{0.29}
\newcommand{\LossLastMean}{0.05}
\newcommand{\BfNanStep}{3}
\newcommand{\MiniBatch}{48}
\newcommand{\NLayers}{24}
\newcommand{\Vocab}{262,144}
\newcommand{\EmbDim}{768}
\newcommand{\QueryPrompt}{task: search result \textbar{} query: }
\newcommand{\DocPrompt}{title: none \textbar{} text: }
\newcommand{\MtebCommit}{62d67f4a05}
\newcommand{\NMtebModels}{194}
\newcommand{\NMtebAbove}{40}
\newcommand{\NMtebAboveSmall}{11}
\newcommand{\NMtebAboveNoSize}{11}

\newcommand{\NMtebBelowStrict}{153}
\newcommand{\TieName}{Lajavaness/bilingual-embedding-base}
\newcommand{\TieParamsM}{278}
\newcommand{\NMtebAboveNdcg}{42}
\newcommand{\NMtebNdcgExtra}{2}
\newcommand{\NdcgExtraAName}{Lajavaness/bilingual-embedding-base}
\newcommand{\NdcgExtraAParamsM}{278}
\newcommand{\NdcgExtraANdcg}{83.8}

\newcommand{\NdcgExtraBName}{Lajavaness/bilingual-embedding-small}
\newcommand{\NdcgExtraBParamsM}{118}
\newcommand{\NdcgExtraBNdcg}{83.2}

\newcommand{\GemmaParamsM}{308}
\newcommand{\MtebTopName}{google/gemini-embedding-001}
\newcommand{\MtebTopRone}{92.0}
\newcommand{\UzTopGap}{17.3}
\newcommand{\SmallestAboveName}{geevec-ai/geevec-embeddings-1.0-lite}
\newcommand{\SmallestAboveParamsM}{366}
\newcommand{\SmallestAboveRone}{77.0}
\newcommand{\SmallCutB}{0.6}
\newcommand{\OpenAiLargeRone}{50.7}
\newcommand{\FtBelUzNdcgTab}{82.6}
\newcommand{\ColabMaxAnchorDiff}{0.4}
\newcommand{\ColabGpu}{T4}
\newcommand{\NUzSpecific}{7}
\newcommand{\NUzSpecificBelow}{5}

\newcommand{\ColabOursRone}{74.7}

\newcommand{\ColabOursParamsM}{308}
\newcommand{\SaidGemmaRone}{45.7}

\newcommand{\DovudEfiveRone}{79.6}

\newcommand{\DovudEfiveParamsM}{278}
\newcommand{\SukhEfiveSmallRone}{72.0}

\newcommand{\SukhEfiveSmallParamsM}{118}
\newcommand{\SukhMinilmRone}{34.8}

\newcommand{\ModernUzBertRone}{47.6}

\newcommand{\FitBgeLegalRone}{83.9}

\newcommand{\FitBgeLegalParamsM}{568}
\newcommand{\JustBaxCyrRone}{51.8}

\newcommand{\ColabBgeRone}{84.8}

\newcommand{\ColabBaseRone}{59.3}

\newcommand{\OursVsDovudEfiveOverlap}{do not overlap}
\newcommand{\OursVsDovudEfiveRoneAbs}{4.9}
\newcommand{\OursVsSukhEfiveSmallOverlap}{overlap}
\newcommand{\OursVsSukhEfiveSmallRoneAbs}{2.7}

\newcommand{\ModelName}{Saidzoda-Uzbek-EmbeddingGemma-300M}

\title{\ModelName:\\Generated Questions Close the Gap on Generated Tests, Not on Belebele}

\author{Tohir Saidzoda \and Madina Abdusalomzoda \and Abubakr Abdullozoda \\
  \textbf{Amin Jalilov} \and \textbf{Faroiz Bobokhon} \\
  Saidzoda AI Lab, Saidzoda Engineering Company, Dushanbe, Tajikistan \\
  \texttt{tohir@saidzoda.com}}

\usepackage{fancyhdr}
\fancypagestyle{plain}{\fancyhf{}\fancyhead[L]{\fontsize{20}{24}\selectfont\textbf{Saidzoda AI Lab}}\fancyfoot[C]{\thepage}}
\begin{document}
\maketitle
\thispagestyle{plain}

\begin{abstract}
The small open embedder EmbeddingGemma-300M, used as released, finds the right passage first for \BaseBelUzRone\% of the Uzbek Belebele retrieval questions.
We present \ModelName, the same model fully fine-tuned for one epoch on \NSetTotal{} pairs: Uzbek questions that our own language model wrote about source passages and that a second model checked, a small share of title-based questions, and English and Russian replay.
On Belebele, the one test not written by our generator, recall@1 rises from \BaseBelUzRone\% to \FtBelUzRone\% and recall@10 from \BaseBelUzRten\% to \FtBelUzRten\%.
Of the \NMtebModels{} models with a published MTEB score on the same test, our model scores above \NMtebBelowStrict, among them OpenAI text-embedding-3-large (\OpenAiLargeRone\%), and level with one; \NMtebAbove{} score higher at recall@1 (\NMtebAboveNdcg{} on nDCG@10), at least \NMtebAboveSmall{} of them open models of up to \SmallCutB{}B parameters, among them the released multilingual-e5-large-instruct and BGE-M3.
We also scored \NUzSpecific{} Uzbek embedders shared on Hugging Face with the same code in one run.
Ours is ahead of the only other Uzbek EmbeddingGemma-300M fine-tune we found (\SaidGemmaRone\%, below the released model in that run) and of \NUzSpecificBelow{} of the \NUzSpecific{} at recall@1, but behind a BGE-M3 fine-tune and behind e5-uz-v3, a smaller E5-base model with \DovudEfiveParamsM{}M parameters (\DovudEfiveRone\%), whose recall@10 interval does not overlap ours.
On Uzbek Wikipedia questions written by our generator, recall@1 rises from \BaseWikiUzRone\% to \FtWikiUzRone\%, within a point of multilingual-e5-large-instruct; this is consistent with generated test questions flattering a model trained on the same generator, though the two tests also differ in domain.
The model also raises Kazakh and Kyrgyz Belebele, which it never saw in training, but not Tajik.
All our Uzbek Belebele questions are in Latin script, so Cyrillic Uzbek retrieval remains untested.

\end{abstract}

\section{Introduction}

Uzbek is written in two scripts, Latin and Cyrillic \citep{mansurov2021uzbek,salaev2022machine}; in the Uzbek text we collected for this work, \PctPoolCyr\% of the passages are in Cyrillic.
A retrieval system for Uzbek therefore meets passages in either script.
Our earlier reports adapted language models to Tajik \citep{saidzoda2026lfm,saidzoda2026qwen3} and fine-tuned multilingual-e5-large-instruct \citep{wang2024me5} for Tajik retrieval \citep{saidzoda2026e5}; companion reports fine-tune EmbeddingGemma-300M \citep{vera2025embeddinggemma} for Tajik \citep{saidzoda2026gemmatg}, for Kazakh \citep{saidzoda2026gemmakk}, and for Tajik, Kazakh, Uzbek and Kyrgyz together \citep{saidzoda2026gemmaca}.
This report gives the Uzbek model of that series.

We ask how far a 300M embedder gets on Uzbek from generated question and passage pairs alone, where it stands among the published scores of other embedders and among Uzbek embedders shared by others, and why two of our test sets disagree about it.
EmbeddingGemma-300M is a natural starting point: it produces \EmbDim-dimensional vectors, and as released it is weak in Uzbek, with Belebele \citep{bandarkar2024belebele} recall@1 of \BaseBelUzRone, against \EfiveBelUzRone{} for the 560M multilingual-e5-large-instruct and \BgeBelUzRone{} for BGE-M3 \citep{chen2024bgem3}.

Our contributions are:
\begin{enumerate}
\item \textbf{The model and its recipe.} EmbeddingGemma-300M fine-tuned on generated Uzbek questions grounded in source passages from a pool that is \PctPoolCyr\% Cyrillic, with the training log and the result files (Sections~\ref{sec:data} and~\ref{sec:recipe}).
\item \textbf{Position against published models.} The model gains \FtVsBaseBelUzRoneAbs{} points of Belebele recall@1; of the \NMtebModels{} models with a published MTEB score on the same test, \NMtebAbove{} score higher at recall@1 (\NMtebAboveNdcg{} on nDCG@10), at least \NMtebAboveSmall{} of them with up to \SmallCutB{}B parameters (Section~\ref{sec:results}).
\item \textbf{Uzbek embedders shared by others, scored by us.} \NUzSpecific{} embedders from Hugging Face, scored with the same code in one run: ours is ahead of \NUzSpecificBelow{} of them at recall@1 and behind two, one of them a smaller E5-base model (Section~\ref{sec:results}).
\item \textbf{Two test sets that disagree.} On generated Wikipedia questions the model comes within a point of the released multilingual-e5-large-instruct; on Belebele it stays \GapMinRone{} to \GapBestRone{} points behind the released 560M models. We check our scoring against the published MTEB results (Section~\ref{sec:results}).
\item \textbf{Transfer.} The Uzbek model raises Kazakh and Kyrgyz Belebele scores but not Tajik (Section~\ref{sec:transfer}).
\end{enumerate}

\section{Four Languages, One Culture}
\label{sec:languages}

Tajik is Persian: Tajik, Iranian and Afghan Persian are mutually intelligible varieties of the same language, and Tajik is written in a modified Cyrillic alphabet \citep{merchant2025connecting}.
Kazakh, Uzbek and Kyrgyz are Turkic languages \citep{glottolog}.
The two groups share one culture, which historians call Turko-Persian \citep{green2019persianate}.
Under the Samanids, who ruled from Bukhara from the ninth century, Persian became a written language of state, and by the tenth century the court poetry of Bukhara had made it a language of government and learning in a region that later stretched from China to the Balkans.
The Turkic dynasties that ruled after the Samanids, from the Ghaznavids and Saljuqs to the Timurids and Shaybanids, kept it as their language of state.
Across much of the region Persian was ``a literate island in a sea of spoken Turkic'', the written language of courts and scholars while many nomadic peoples spoke Turkic; as \citet{green2019persianate} notes, a learned language of this kind is ``geographically broad but socially shallow''.
For centuries Bukhara, Samarkand, Tashkent and Kokand were also centres of Islamic learning, and their madrasas were still numerous on the eve of the Russian invasion: even at the end of the nineteenth century Samarkand province alone had fifty-eight, and the madrasas of Kokand attracted students even from Bukhara \citep{khalid1998politics}.
Writers of the time counted between 200 and 400 madrasas in the Emirate of Bukhara, whose students came from Iran, Afghanistan, India, Kashgar, Crimea, Tatarstan and the North Caucasus \citep{bobojonova2022madrasahs}; Bukhara was a common destination for Tatar scholars, and nomadic families hired teachers from Bukhara for their children \citep{khalid1998politics}.
Bedil, whose Persian poetry was widely read in Afghanistan and Transoxiana, was born in India to a family of the Arlas, a Chaghatay Turkic tribe \citep{ferhadi1992bidil}.

This long contact left a shared vocabulary.
The names of the days of the week in Uzbek, Kazakh and Kyrgyz come from Persian \citep{rosenfeld1996week}; Uzbek surnames are mostly of Arabic or Persian origin \citep{koziyeva2022anthroponyms}; and the Tajik of Bukhara has taken Uzbek words, suffixes and even the question particle \textit{mi}, while almost all of its speakers also speak Uzbek \citep{ido2014bukharan}.
The Russian Empire invaded the region in the 1860s and 1870s.
Under Soviet rule the madrasas were closed: by 1927 madrasa education had been abolished in Tashkent and cut sharply in Bukhara and Samarkand, before the assault on Islam of the 1930s.
The national-territorial delimitation of 1924 created national republics in place of Turkestan, Bukhara and Khiva, and the alphabet was changed twice, Uzbek for example moving from the Arabic script to Latin and, in 1940, to Cyrillic \citep{khalid2015making}.
The Soviet period also added the Russian endings \textit{-ov} and \textit{-ova} to these surnames, a custom that continues today \citep{koziyeva2022anthroponyms}.

\section{Related Work}
\label{sec:related}

\paragraph{Multilingual embedders.}
Most open multilingual embedders build on XLM-RoBERTa \citep{conneau2020unsupervised}, among them multilingual E5 \citep{wang2024me5} and BGE-M3 \citep{chen2024bgem3}; EmbeddingGemma \citep{vera2025embeddinggemma} is a 300M encoder initialised from Gemma 3 \citep{gemmateam2025gemma3}.
MTEB and MMTEB \citep{muennighoff2023mteb,enevoldsen2025mmteb} measure them across many languages; Belebele used as retrieval covers Uzbek in Latin script.

\paragraph{Uzbek.}
Uzbek has a monolingual BERT \citep{mansurov2021uzbert}, a text classification dataset \citep{kuriyozov2023text} and tools to convert between its alphabets \citep{mansurov2021uzbek,salaev2022machine}; Turkic Central Asian resources are surveyed by \citet{veitsman2025recent}.
The closest retrieval work is a study of Uzbek legal question answering that builds an expert-annotated legal retrieval benchmark, fine-tunes a retriever for it, and also scores released embedders, among them EmbeddingGemma-300M, on an Uzbek retrieval subset, where the released EmbeddingGemma ranks below several larger models \citep{danielyan2026uzbek}. Its benchmark is domain-specific (legal) and its questions were annotated by experts, which is the kind of evaluation our report lacks; its numbers use a different metric and question set, so we do not compare them with ours.
An idiom benchmark for Turkic languages includes Uzbek semantic retrieval of idioms \citep{aslantas2026idiom}.
In a literature search of November 2026 (arXiv, the ACL Anthology and web search) we found no paper on an Uzbek embedder trained on general-domain question and passage pairs, and no Cyrillic Uzbek retrieval test; this does not rule out work we missed.
Several Uzbek embedders are shared on Hugging Face without a paper; our search was by name and language tag and is not exhaustive.
e5-uz-v3\footnote{\url{https://huggingface.co/Dovud-Asadov/e5-uz-v3}} fine-tunes multilingual-e5-base on Uzbek query, passage and negative triplets whose source its card does not state; uzbek-e5-small and uzbek-minilm\footnote{\url{https://huggingface.co/sukhrobnurali/uzbek-e5-small}, \url{https://huggingface.co/sukhrobnurali/uzbek-minilm}} train small encoders on Uzbek Wikipedia title and paragraph pairs, Uzbek and English translation pairs and Latin and Cyrillic sentence pairs; uz\_embeddinggemma-300m\footnote{\url{https://huggingface.co/Saidakmal/uz_embeddinggemma-300m}} fine-tunes EmbeddingGemma-300M on Natural Questions data; ModernUzBERT\footnote{\url{https://huggingface.co/Orzumurod/ModernUzBERT}} is a ModernBERT encoder fine-tuned on Uzbek question and answer pairs, mostly legal; and two BGE-M3 fine-tunes target Uzbek labour law and Cyrillic Uzbek.\footnote{\url{https://huggingface.co/fitlemon/bge-m3-uz-legal-matryoshka}, \url{https://huggingface.co/Just-Bax/bge-m3-uzbek-cyrillic}}
None of these reports a Belebele score, and each uses its own test, so we scored them ourselves on our Uzbek Belebele set (Section~\ref{sec:results}).
Vocabulary-trimmed copies of released embedders tagged for Uzbek also exist, but they are built for Southern Uzbek in Arabic script, not the Latin script of our test, so we left them out (a Kazakh copy of this kind was scored in our Kazakh report \citep{saidzoda2026gemmakk}).\footnote{For example \url{https://huggingface.co/alphaedge-ai/embeddinggemma-uzs-32768}.}

\paragraph{Training on generated questions.}
Training retrievers on questions written by a language model goes back to InPars, Promptagator and GPL \citep{bonifacio2022inpars,dai2022promptagator,wang2022gpl}, and has been used to build training data in many languages \citep{thakur2024swimir}.
Test sets built the same way may favour systems close to the generator \citep{rahmani2024synthetic,rahmani2025bias}; our results give an example of how much.
We train with the in-batch multiple-negatives loss \citep{henderson2017smartreply} with gradient caching \citep{gao2021gradcache} in sentence-transformers \citep{reimers2019sbert}, with hard negatives mined as in NV-Retriever \citep{moreira2024nvretriever}.

\section{Data and Benchmark}
\label{sec:data}

\paragraph{Source passages.}
According to our data-generation records, the Uzbek passage pool held \NPoolTotal{} passages, \NPoolCyr{} in Cyrillic and \NPoolLat{} in Latin script (\PctPoolCyr\% Cyrillic), from the Uzbek national encyclopedia (\NPoolEnc, Cyrillic), Uzbek Wikipedia (\NPoolWiki), news sites (\NPoolNews) and books (\NPoolBooks).

\paragraph{Grounded question and passage pairs.}
Our Central Asian fine-tune of a 27B Qwen model wrote questions about these passages, in the script of each passage, and the released Qwen3.6-27B checked that each question is answered by its passage and that the answer is correct; only questions that passed were kept, and the passage itself, not the generated answer, is the positive.
The two models are of the same family, so the check is not fully independent.
This gave \NUzGrounded{} checked rows.
Before any pair was built, Wikipedia articles for testing were frozen by a hash-based split; \NUzDropHeld{} rows about held-out articles and \NUzDropDup{} duplicate questions were dropped, as was any positive that shares a 13-word sequence with a Belebele or replay test passage, leaving \NUzPool{} pairs over \NUzUniqPos{} distinct passages.
We did not count the script of the kept pairs; the pool is \PctPoolCyr\% Cyrillic, but generation and checking may have kept the two scripts at different rates.
We call these questions grounded, to separate them from the title questions below; they are generated, not written by people.

\paragraph{Training set.}
Table~\ref{tab:data} lists the \NSetTotal{} pairs: all grounded pairs, \NSetTitle{} title-based Latin pairs from an earlier experiment, whose question asks about the subject of a Wikipedia article (\PctTitle\%), and English and Russian replay (\NSetReplay{} pairs, \PctReplay\%) from Natural Questions \citep{kwiatkowski2019nq}, MIRACL \citep{zhang2023miracl} and a Russian hard-negative set (ru-HNP).
\NWithNeg{} of the Uzbek pairs (\PctWithNeg\%) carry one hard negative, mined with the released BGE-M3 \citep{chen2024bgem3} from ranks 10 to 50 of the passage pool, from a different article than the positive and with a score below 0.95 times that of the positive \citep{moreira2024nvretriever}.

\begin{table}[t]\centering\footnotesize\setlength{\tabcolsep}{4pt}
\begin{tabular}{lr}
\toprule
Part & Pairs \\
\midrule
Uzbek, grounded questions & \NSetUz \\
Uzbek, title questions & \NSetTitle \\
English replay & \NSetReplayEn \\
Russian replay & \NSetReplayRu \\
\midrule
Total & \NSetTotal \\
\bottomrule
\end{tabular}
\caption{Training pairs of our model, as counted by the training run.}
\label{tab:data}
\end{table}

\paragraph{Test sets.}
\begin{itemize}
\item \textbf{Belebele} \citep{bandarkar2024belebele}, Uzbek in Latin script: \NBelUzQ{} questions, each to be matched to its own passage among \NBelUzCorpus{} distinct passages, as in the Belebele retrieval task of MMTEB \citep{enevoldsen2025mmteb}. Belebele is fully parallel across languages, and it is the only test not produced by our generator, so our main claims rest on it.
\item \textbf{Wikipedia, grounded questions}: \NWikiUzQ{} generated questions on held-out articles, frozen before training, searched over \NWikiUzCorpus{} passages. \NWikiUzLat{} of the \NWikiUzQ{} questions are in Latin script.
\item \textbf{Wikipedia, earlier set}: \NTitleUzQ{} questions on held-out articles from an earlier experiment of ours, over \NTitleUzCorpus{} passages; its run notes describe it as article lookup, and we could not trace the script that built it, so we report it only for completeness.
\item \textbf{Kazakh, Kyrgyz and Tajik Belebele, and Tajik law}, to measure transfer, and \textbf{Russian and English Belebele}, to check the replay languages.
\end{itemize}
We report recall@1 and recall@10 with 95\% bootstrap intervals for recall@10 (1,000 resamples over questions, with the passages fixed; Belebele has several questions per passage, so these intervals are somewhat too narrow); the result files hold no intervals for recall@1 and no per-question ranks, so we cannot run paired tests.
All models are scored with the same script in bfloat16, each with its own prompts: for EmbeddingGemma ``\QueryPrompt'' and ``\DocPrompt'', for multilingual-e5-large-instruct the web-search instruction on queries, and none for BGE-M3.

\section{Training Recipe}
\label{sec:recipe}

We start from the released EmbeddingGemma-300M \citep{vera2025embeddinggemma}: a Gemma 3 encoder with \NLayers{} layers, a vocabulary of \Vocab{} tokens and \EmbDim-dimensional output vectors.
Its tokenizer splits an Uzbek word into \FertUz{} tokens on average, against \FertRu{} for Russian and \FertEn{} for English.

The recipe is the one of our Tajik model \citep{saidzoda2026gemmatg}: full fine-tuning with the cached multiple-negatives ranking loss (in-batch negatives plus the mined negative, scale 20), global batch 512, learning rate \TrainLr{} with linear decay and 5\% warm-up, one epoch, sequences up to 512 tokens, seed 42, fp32 with eager attention, and the model's own query and document prompts, on anchors and passages exactly as at inference.
Each batch is drawn from one part of the training set, parts are sampled in proportion to their size, and no text appears twice in a batch.
The fp32 setting follows a bfloat16 test run on this backbone in which the loss became non-finite at step \BfNanStep{} and the training framework logged it as zero \citep{saidzoda2026gemmatg}.
The epoch took \Steps{} steps on one H100 GPU. According to the corrections in our run notes, the run was moved from a shared card, where a smaller gradient-caching mini-batch was planned, to a full card with a mini-batch of \MiniBatch{}; the global batch was unchanged, but in fp32 the cached loss can differ slightly with the mini-batch, and our other models in this series used a smaller one. We do not report the training time as a comparable figure.
The training pairs as counted by the run are \SetsMatch{} to Table~\ref{tab:data}.

\begin{figure}[t]\centering
\includegraphics[width=0.9\columnwidth]{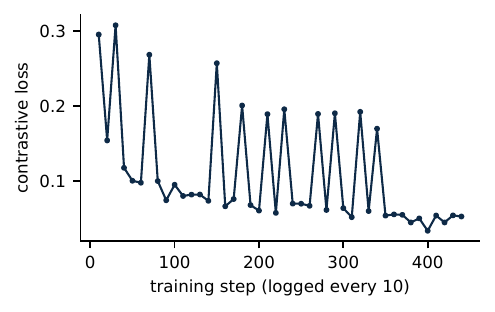}
\caption{Training loss of \ModelName, logged every 10 steps.}
\label{fig:loss}
\end{figure}

The logged loss is that of one batch every 10 steps, so it varies from step to step (Figure~\ref{fig:loss}); it is \LossFirst{} at the first logged step and \LossLastMean{} on average over the last five, with no sign of divergence.

\section{Results}
\label{sec:results}

\begin{table*}[t]\centering\small
\begin{tabular}{lrrr}
\toprule
Test set (questions) & EmbeddingGemma-300M & Ours & Change \\
\midrule
\multicolumn{4}{l}{\emph{Recall@10, with 95\% bootstrap intervals}} \\
Belebele Uzbek (\NBelUzQ) & \BaseBelUzRten\ {\scriptsize[\BaseBelUzLo, \BaseBelUzHi]} & \FtBelUzRten\ {\scriptsize[\FtBelUzLo, \FtBelUzHi]} & \FtVsBaseBelUzRten \\
Wikipedia, grounded questions (\NWikiUzQ) & \BaseWikiUzRten\ {\scriptsize[\BaseWikiUzLo, \BaseWikiUzHi]} & \FtWikiUzRten\ {\scriptsize[\FtWikiUzLo, \FtWikiUzHi]} & \FtVsBaseWikiUzRten \\
Wikipedia, earlier set (\NTitleUzQ) & \BaseTitleUzRten\ {\scriptsize[\BaseTitleUzLo, \BaseTitleUzHi]} & \FtTitleUzRten\ {\scriptsize[\FtTitleUzLo, \FtTitleUzHi]} & \FtVsBaseTitleUzRten \\
Belebele Russian (\NRuQ) & \BaseRuRten\ {\scriptsize[\BaseRuLo, \BaseRuHi]} & \FtRuRten\ {\scriptsize[\FtRuLo, \FtRuHi]} & \FtVsBaseRuRten \\
Belebele English (\NEnQ) & \BaseEnRten\ {\scriptsize[\BaseEnLo, \BaseEnHi]} & \FtEnRten\ {\scriptsize[\FtEnLo, \FtEnHi]} & \FtVsBaseEnRten \\
\midrule
\multicolumn{4}{l}{\emph{Recall@1}} \\
Belebele Uzbek & \BaseBelUzRone & \FtBelUzRone & \FtVsBaseBelUzRone \\
Wikipedia, grounded questions & \BaseWikiUzRone & \FtWikiUzRone & \FtVsBaseWikiUzRone \\
Wikipedia, earlier set & \BaseTitleUzRone & \FtTitleUzRone & \FtVsBaseTitleUzRone \\
Belebele Russian & \BaseRuRone & \FtRuRone & \FtVsBaseRuRone \\
Belebele English & \BaseEnRone & \FtEnRone & \FtVsBaseEnRone \\
\bottomrule
\end{tabular}
\caption{Uzbek, Russian and English retrieval (percent) of EmbeddingGemma-300M as released and after our fine-tuning; change in points. The grounded Wikipedia questions were written by the same generator family as the training questions, and the earlier Wikipedia set comes from an earlier experiment of ours (Section~\ref{sec:data}); Belebele is the only set not written by us.}
\label{tab:main}
\end{table*}

\paragraph{Gains over the released model.}
Table~\ref{tab:main} compares our model with EmbeddingGemma-300M as released.
On Belebele Uzbek, recall@1 rises from \BaseBelUzRone{} to \FtBelUzRone{} (a gain of \FtVsBaseBelUzRoneAbs{} points) and recall@10 from \BaseBelUzRten{} to \FtBelUzRten, with recall@10 intervals that \FtVsBaseBelUzOverlap; the result files hold no recall@1 intervals, so this and every other recall@1 difference in this report is a point estimate, and differences of about a point are within the noise.
On the Wikipedia questions written by our generator, recall@1 rises from \BaseWikiUzRone{} to \FtWikiUzRone, and on the earlier Wikipedia set from \BaseTitleUzRone{} to \FtTitleUzRone; that set starts near its ceiling at recall@10.
Russian and English recall@10 change little (\FtRuRten{} and \FtEnRten; Russian intervals \FtVsBaseRuOverlap, English intervals \FtVsBaseEnOverlap); the recall@1 point estimates are \FtVsBaseRuRoneAbs{} and \FtVsBaseEnRoneAbs{} points lower.

\begin{table*}[t]\centering\small
\begin{tabular}{llrrrrrr}
\toprule
& & \multicolumn{2}{c}{Belebele Uzbek} & \multicolumn{2}{c}{Wikipedia, grounded} & \multicolumn{2}{c}{Wikipedia, earlier} \\
Model & Size & R@1 & R@10 & R@1 & R@10 & R@1 & R@10 \\
\midrule
EmbeddingGemma-300M & 0.31B & \BaseBelUzRone & \BaseBelUzRten & \BaseWikiUzRone & \BaseWikiUzRten & \BaseTitleUzRone & \BaseTitleUzRten \\
Ours (Uzbek) & 0.31B & \FtBelUzRone & \FtBelUzRten & \FtWikiUzRone & \FtWikiUzRten & \FtTitleUzRone & \FtTitleUzRten \\
Four-language model & 0.31B & \CaBelUzRone & \CaBelUzRten & \CaWikiUzRone & \CaWikiUzRten & \CaTitleUzRone & \CaTitleUzRten \\
\midrule
multilingual-e5-large-instruct & 0.56B & \EfiveBelUzRone & \EfiveBelUzRten & \EfiveWikiUzRone & \EfiveWikiUzRten & \EfiveTitleUzRone & \EfiveTitleUzRten \\
BGE-M3 & 0.57B & \BgeBelUzRone & \BgeBelUzRten & n/a & n/a & n/a & n/a \\
\bottomrule
\end{tabular}
\caption{Uzbek retrieval (percent) of our model, our four-language EmbeddingGemma model, and the 560M embedders. The four-language EmbeddingGemma model is our earlier published model. Published scores of further models are in Table~\ref{tab:published}, and Uzbek models shared by others in Table~\ref{tab:uzspecific}. n/a: not scored on that set.}
\label{tab:compare}
\end{table*}

\begin{figure}[t]\centering
\includegraphics[width=0.95\columnwidth]{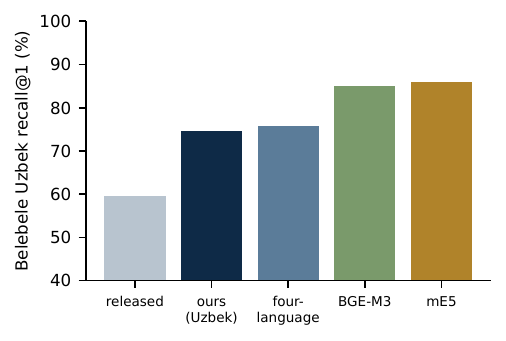}
\caption{Belebele Uzbek recall@1: EmbeddingGemma-300M as released, our Uzbek model, our four-language EmbeddingGemma model, and BGE-M3 and multilingual-e5-large-instruct (mE5) as released.}
\label{fig:bel}
\end{figure}

\paragraph{Against the 560M models.}
Table~\ref{tab:compare} and Figure~\ref{fig:bel} put the result next to larger models.
On the generated Wikipedia questions our model is within a point of multilingual-e5-large-instruct used as released (recall@1 \FtWikiUzRone{} against \EfiveWikiUzRone, recall@10 intervals \FtVsEfiveWikiUzOverlap); BGE-M3 was not scored on this set.
On Belebele it is not: multilingual-e5-large-instruct reaches \EfiveBelUzRone{} and BGE-M3 \BgeBelUzRone{} at recall@1, \GapMinRone{} to \GapBestRone{} points above our model, and the recall@10 intervals of our model and each of them do not overlap.
So on the test our generator wrote, the fine-tuned 300M model comes within a point of multilingual-e5-large-instruct, while on Belebele the gap to that model narrows only from \EfiveVsBaseBelUzRoneAbs{} points to \FtVsEfiveBelUzRoneAbs.
This is consistent with generated test questions flattering a model trained on questions from the same generator, but the two tests also differ in domain (Wikipedia against news and travel passages) and in question type, and the released models may simply be better at reading-comprehension questions; we did not separate these explanations.

\paragraph{Checking our scoring.}
For the three released models, our Belebele Uzbek recall@1 is within \MtebMaxDiff{} points of the scores in the published MTEB results (Table~\ref{tab:mteb}).\footnote{\url{https://github.com/embeddings-benchmark/results}, files \texttt{BelebeleRetrieval.json}, read 6 and 18 November 2026; Table~\ref{tab:published} uses commit \MtebCommit.}
This checks our scorer on the released models, despite possible differences in prompts between the two setups; it says nothing about our own model, which is not in MTEB.

\begin{table}[t]\centering\footnotesize\setlength{\tabcolsep}{4pt}
\begin{tabular}{lrr}
\toprule
Model & MTEB & Ours \\
\midrule
EmbeddingGemma-300M & \MtebBaseBelUzRone & \BaseBelUzRone \\
mE5-large-instruct & \MtebEfiveBelUzRone & \EfiveBelUzRone \\
BGE-M3 & \MtebBgeBelUzRone & \BgeBelUzRone \\
\bottomrule
\end{tabular}
\caption{Belebele Uzbek retrieval, recall@1 (percent) of the three released models, as published in the MTEB results repository (same-language subset) and as scored by us. mE5 is multilingual-e5-large-instruct.}
\label{tab:mteb}
\end{table}

\paragraph{Against published models.}
\begin{table*}[t]\centering\small
\begin{tabular}{lrrr}
\toprule
Model & Parameters & R@1 & nDCG@10 \\
\midrule
google/gemini-embedding-001 & API & 92.0 & 95.5 \\
Mira190/Euler-Legal-Embedding-V1 & 8.00B & 90.9 & 95.0 \\
Octen/Octen-Embedding-8B & 7.57B & 90.8 & 94.9 \\
ai-sage/Giga-Embeddings-instruct-3B-0826 & 3.15B & 90.1 & 94.5 \\
Qwen/Qwen3-Embedding-8B & 7.57B & 90.0 & 94.6 \\
ai-sage/Giga-Embeddings-instruct-10B-A1.8B-0826 & 10.48B & 89.9 & 94.2 \\
nvidia/llama-embed-nemotron-8b & 7.50B & 89.8 & 94.2 \\
geevec-ai/geevec-embeddings-1.0 & API & 89.6 & 94.2 \\
microsoft/harrier-oss-v1-27b & 27.01B & 88.8 & 93.4 \\
tencent/KaLM-Embedding-Gemma3-12B-2511 & n/a & 87.6 & 92.8 \\
intfloat/multilingual-e5-large-instruct & 0.56B & 86.3 & 91.2 \\
BAAI/bge-m3 & 0.57B & 84.9 & 90.9 \\
nomic-ai/nomic-embed-text-v2-moe & 0.48B & 83.1 & 89.3 \\
manu/bge-m3-custom-fr & 0.57B & 82.7 & 89.3 \\
Snowflake/snowflake-arctic-embed-l-v2.0 & 0.57B & 81.8 & 87.9 \\
Lajavaness/bilingual-embedding-large & 0.56B & 80.7 & 88.0 \\
OrdalieTech/Solon-embeddings-large-0.1 & 0.56B & 80.1 & 87.1 \\
jinaai/jina-embeddings-v3 & 0.57B & 80.0 & 86.3 \\
intfloat/multilingual-e5-large & 0.56B & 77.6 & 85.6 \\
geevec-ai/geevec-embeddings-1.0-lite & 0.37B & 77.0 & 84.4 \\
microsoft/harrier-oss-v1-0.6b & 0.60B & 75.7 & 83.9 \\
\textbf{\ModelName{} (ours, scored by us)} & 0.31B & \FtBelUzRone & 82.6 \\
Lajavaness/bilingual-embedding-base & 0.28B & 74.7 & 83.8 \\
Lajavaness/bilingual-embedding-small & 0.12B & 74.1 & 83.2 \\
google/embeddinggemma-300m & 0.31B & 59.1 & 68.0 \\
openai/text-embedding-3-large & API & 50.7 & 60.8 \\
\bottomrule
\end{tabular}
\caption{Uzbek Belebele retrieval (percent): published MTEB scores (BelebeleRetrieval, uzn\_Latn-uzn\_Latn, test; results repository commit \MtebCommit, \NMtebModels{} models) and our model as scored by us; our scoring of the three released models in Table~\ref{tab:mteb} is within \MtebMaxDiff{} points of their published recall@1. Rows: the ten highest-scoring models, every model with a published count of 0.6B parameters or fewer that scores above or level with ours at recall@1 or above ours at nDCG@10, the released EmbeddingGemma-300M and OpenAI text-embedding-3-large. Parameter counts are from the MTEB model metadata; API: closed model, no count published; n/a: open model without a count in the metadata. nDCG@10 is the main MTEB score. Our row comes from our own server run.}
\label{tab:published}
\end{table*}

Table~\ref{tab:published} places our model among all published MTEB scores on the same Uzbek Belebele subset.
Of the \NMtebModels{} models with a published score, \NMtebAbove{} score higher than ours at recall@1.
The highest, \MtebTopName, reaches \MtebTopRone, \UzTopGap{} points above ours, and the ten best are large models built on language models of several billion parameters, or closed models behind an API.
Smaller models score higher too: \NMtebAboveSmall{} open models with a published parameter count of up to \SmallCutB{}B are above ours, the smallest of them \SmallestAboveName{} with \SmallestAboveParamsM{}M parameters (\SmallestAboveRone); our model has \GemmaParamsM{}M. A further \NMtebAboveNoSize{} models above ours publish no parameter count, so the number of small models above ours is a lower bound.
These counts are at recall@1. On nDCG@10, the main MTEB score, \NMtebAboveNdcg{} models are above ours; the \NMtebNdcgExtra{} extra ones are both smaller than ours: \NdcgExtraAName{} (\NdcgExtraAParamsM{}M parameters, \NdcgExtraANdcg{} against our \FtBelUzNdcgTab, level with ours at recall@1) and \NdcgExtraBName{} (\NdcgExtraBParamsM{}M, \NdcgExtraBNdcg). So the smallest model above ours is \SmallestAboveName{} only at recall@1.
So our model is not the strongest small Uzbek embedder.
Fine-tuning moves EmbeddingGemma-300M from \BaseBelUzRone{} to \FtBelUzRone, above \NMtebBelowStrict{} of the \NMtebModels{} published models, among them OpenAI text-embedding-3-large (\OpenAiLargeRone), and level with one, \TieName{} (\TieParamsM{}M parameters).
The table mixes two sources, published scores and our own scoring of our model; for three released models the two differ by at most \MtebMaxDiff{} points (Table~\ref{tab:mteb}).
Uzbek embedders shared by others on Hugging Face are not in MTEB, so we scored them ourselves.

\paragraph{Against Uzbek embedders shared by others.}
\begin{table*}[t]\centering\small
\begin{tabular}{lrrrrr}
\toprule
Model & Parameters & R@1 & R@10 & 95\% interval & nDCG@10 \\
\midrule
fitlemon/bge-m3-uz-legal-matryoshka & 0.57B & 83.9 & 95.4 & [93.9, 96.8] & 89.9 \\
Dovud-Asadov/e5-uz-v3 & 0.28B & 79.6 & 94.7 & [93.0, 96.1] & 87.4 \\
\textbf{\ModelName{} (ours)} & 0.31B & 74.7 & 90.2 & [88.2, 92.3] & 82.5 \\
sukhrobnurali/uzbek-e5-small\textsuperscript{a} & 0.12B & 72.0 & 89.0 & [86.9, 91.0] & 80.5 \\
Just-Bax/bge-m3-uzbek-cyrillic\textsuperscript{b} & 0.57B & 51.8 & 82.4 & [79.9, 84.9] & 66.7 \\
Orzumurod/ModernUzBERT & 0.15B & 47.6 & 76.9 & [74.0, 79.6] & 61.8 \\
Saidakmal/uz\_embeddinggemma-300m & 0.31B & 45.7 & 72.1 & [69.1, 75.0] & 58.6 \\
sukhrobnurali/uzbek-minilm\textsuperscript{a} & 0.12B & 34.8 & 63.0 & [59.9, 66.0] & 48.2 \\
\midrule
\multicolumn{6}{l}{\emph{Released models, scored in the same run as a check}} \\
BAAI/bge-m3 (released) & 0.57B & 84.8 & 96.1 & [94.9, 97.3] & 90.7 \\
google/embeddinggemma-300m (released) & 0.31B & 59.3 & 77.2 & [74.4, 79.9] & 68.0 \\
\bottomrule
\end{tabular}
\caption{Uzbek embedders shared on Hugging Face, our model and two released models, all scored by us in one run on one \ColabGpu{} GPU with the same code and the same Uzbek Belebele set (percent; \NBelUzQ{} questions, \NBelUzCorpus{} passages, Latin script). Each model is used as its card prescribes: the E5-based models with query and passage prefixes, EmbeddingGemma models with their own prompts, bge-m3-uzbek-cyrillic with the CLS pooling its card states (the repository has no sentence-transformers configuration), the others without a prompt. \textsuperscript{a}~The model card lists FLORES+ dev among the training data, and Belebele passages are drawn from FLORES, so the test passages may have been seen in training. \textsuperscript{b}~Trained on Cyrillic Uzbek only; the test is in Latin script. The three models we had scored before (ours, and BGE-M3 and EmbeddingGemma-300M as released) reproduce their earlier recall@1 within \ColabMaxAnchorDiff{} points (our nDCG@10 is \FtBelUzNdcgTab{} in the server run), so this run is comparable with Table~\ref{tab:main}, but its rows should be compared with each other. Intervals: 95\% bootstrap intervals for recall@10.}
\label{tab:uzspecific}
\end{table*}

Table~\ref{tab:uzspecific} gives \NUzSpecific{} Uzbek embedders shared on Hugging Face (Section~\ref{sec:related}), our model and two released models, all scored in one run with the same code on the same Uzbek Belebele set.
The three models we had scored before (ours, and BGE-M3 and EmbeddingGemma-300M as released) reproduce their earlier recall@1 within \ColabMaxAnchorDiff{} points (our model: \ColabOursRone{} here, \FtBelUzRone{} in Table~\ref{tab:main}), so the run is comparable, and its rows are compared with each other.
Two of these models are ahead of ours, as is the released BGE-M3 (\ColabBgeRone).
One is a BGE-M3 fine-tune for Uzbek labour law (\FitBgeLegalRone{} at recall@1, \FitBgeLegalParamsM{}M parameters), about the level of the released BGE-M3 it starts from.
The other is e5-uz-v3 (\DovudEfiveRone{} at recall@1), an E5-base fine-tune with \DovudEfiveParamsM{}M parameters, fewer than our \ColabOursParamsM{}M: it is \OursVsDovudEfiveRoneAbs{} points ahead of ours at recall@1, and the recall@10 intervals of the two \OursVsDovudEfiveOverlap. Its card does not say where its training triplets come from, so we cannot tell whether they overlap Belebele; on what we can see, a smaller model trained by someone else retrieves Uzbek Belebele passages better than ours.
Ours is ahead of the other \NUzSpecificBelow{} at recall@1.
The closest is uzbek-e5-small (\SukhEfiveSmallRone, \SukhEfiveSmallParamsM{}M parameters), \OursVsSukhEfiveSmallRoneAbs{} points behind ours, with recall@10 intervals that \OursVsSukhEfiveSmallOverlap, so the two are not separated; its card lists FLORES+ dev among its training data, and Belebele passages are drawn from FLORES, so it may have seen test passages.
The only other EmbeddingGemma-300M fine-tune we found, uz\_embeddinggemma-300m, scores \SaidGemmaRone, below the released EmbeddingGemma-300M in this run (\ColabBaseRone).
ModernUzBERT (\ModernUzBertRone) and uzbek-minilm (\SukhMinilmRone) are further behind, and the Cyrillic-only BGE-M3 fine-tune scores \JustBaxCyrRone{} on this Latin-script test, which says more about the script mismatch than about the model.
Our test writes the Uzbek letters o' and g' with a plain apostrophe; models trained on text that writes them with the modifier letter turned comma instead may be slightly handicapped, and we did not fold the two.

\paragraph{Effects outside Uzbek.}
\label{sec:transfer}
Table~\ref{tab:transfer} shows the other languages.
Our Uzbek model, which saw no Kazakh or Kyrgyz pairs, raises Kazakh Belebele recall@1 from \BaseBelKkRone{} to \FtBelKkRone{} and Kyrgyz from \BaseBelKyRone{} to \FtBelKyRone, with recall@10 intervals that \FtVsBaseBelKkOverlap{} in both.
Belebele is fully parallel, so these are the same questions and passages in three languages, not independent evidence, and our 13-word decontamination compared Uzbek positives only with the Belebele and replay test passages, not with the Kazakh and Kyrgyz ones.
It does not improve Tajik Belebele (\FtBelTgRone{} against \BaseBelTgRone), but it raises Tajik law recall@10 from \BaseLawRten{} to \FtLawRten, far below the \TgLawRten{} of our Tajik model.
Our Tajik model, trained without any Turkic pairs, also raises Uzbek Belebele, to \TgBelUzRone, so much of this transfer may be general retrieval training or adaptation to the Belebele format, not only language similarity; shared Cyrillic script is another candidate, since about half the Uzbek pool is Cyrillic and Kazakh and Kyrgyz Belebele are Cyrillic, although the Tajik set, also Cyrillic, did not improve. We did not test these explanations.

\begin{table}[t]\centering\footnotesize\setlength{\tabcolsep}{3.5pt}
\begin{tabular}{lrrrr}
\toprule
Belebele R@1 & Released & Ours (uz) & Kazakh & Tajik \\
\midrule
Uzbek & \BaseBelUzRone & \FtBelUzRone & \KkBelUzRone & \TgBelUzRone \\
Kazakh & \BaseBelKkRone & \FtBelKkRone & \KkBelKkRone & \TgBelKkRone \\
Kyrgyz & \BaseBelKyRone & \FtBelKyRone & \KkBelKyRone & \TgBelKyRone \\
Tajik & \BaseBelTgRone & \FtBelTgRone & \KkBelTgRone & \TgBelTgRone \\
\midrule
Tajik law R@10 & \BaseLawRten & \FtLawRten & \KkLawRten & \TgLawRten \\
\bottomrule
\end{tabular}
\caption{Transfer to the other languages (percent): EmbeddingGemma-300M as released, our Uzbek model, and our Kazakh and Tajik models trained the same way. No model here saw Kyrgyz training pairs.}
\label{tab:transfer}
\end{table}

\paragraph{An exploratory comparison with a four-language model.}
Our four-language EmbeddingGemma model \citep{saidzoda2026gemmaca}, whose result file ships with this report, trained on Tajik, Kazakh, Uzbek and Kyrgyz pairs, scores \CaBelUzRone{} on Uzbek Belebele against \FtBelUzRone{} for our Uzbek model, and \CaWikiUzRone{} against \FtWikiUzRone{} on the grounded Wikipedia questions, with overlapping recall@10 intervals on both.
It was trained differently (it started from our Tajik model and used a capped sample of the Uzbek pairs), so this is not a controlled comparison; the difference of about a point is within the noise.

\section{Discussion}
\label{sec:discussion}

\paragraph{The remaining gap on Belebele.}
We did not retrain the model to close the gap to e5-uz-v3; one epoch of the same recipe on a different backbone, such as multilingual-e5-base, would be the direct test of whether the backbone or our data explains it.
Our training questions and the grounded Wikipedia test questions come from the same generator and partly from the same kind of source passages, while Belebele asks reading-comprehension questions about short news and travel passages.
The model's smaller size, its different pretraining, the question style and the domain are all candidate explanations for the gap; we did not test them.
The hard negatives were mined with the released BGE-M3, one of the two models we compare against on Belebele, and the questions were checked by a model of the same family as the generator; we do not know how either affects the comparison.

\paragraph{When to use which model.}
For Uzbek alone, the published scores and our own scoring favour other models: large or closed embedders score far higher on Belebele, at least \NMtebAboveSmall{} open models of up to \SmallCutB{}B parameters score higher (Table~\ref{tab:published}), and among Uzbek embedders shared by others, e5-uz-v3 is ahead of ours with fewer parameters (Table~\ref{tab:uzspecific}).
The released multilingual-e5-large-instruct and BGE-M3 scored \GapMinRone{} to \GapBestRone{} points higher than ours in our tests.
Our model raises Uzbek Belebele recall@1 by \FtVsBaseBelUzRoneAbs{} points over the released EmbeddingGemma-300M, so it is the better choice only where an EmbeddingGemma model is already in use, or where its prompts, its \EmbDim-dimensional vectors or its licence suit a system better; we did not measure its speed or memory against the other models.
Where Tajik, Kazakh or Kyrgyz are also needed, our four-language model serves all four with Uzbek scores close to this one (Section~\ref{sec:results}).

\paragraph{Costs.}
The recall@1 point estimates for Russian and English are \FtVsBaseRuRoneAbs{} and \FtVsBaseEnRoneAbs{} points lower, although \PctReplay\% of the pairs are replay in those languages; we did not train without replay or with more of it.

\section{Release}
\label{sec:release}

\paragraph{What we release.}
The model is on the Hugging Face Hub as \texttt{Tohirju/\allowbreak\ModelName} in sentence-transformers format with its prompts, together with its training log and the result files behind every score in this report.
Access is given on request: the repository is public, and each request is approved by us.
The training pairs and the code are available on request.

\paragraph{Licence.}
EmbeddingGemma-300M is distributed under the Gemma Terms of Use (\texttt{ai.google.dev/gemma/terms}), and our weights are a model derivative under those terms: the repository states that the weights were modified, includes the Terms and the Gemma Prohibited Use Policy, and passes their use restrictions on to every user, and the access gate requires accepting them.
In addition, our model is offered under the Saidzoda model licence: organisations with revenue need a paid licence, while startups and individuals without revenue may use it free of charge until they earn from it; where the two conflict, the Gemma Terms govern.
Access requests go through \texttt{ai.saidzoda.com/access}.

\paragraph{How to use it.}
Load the model with sentence-transformers, encode questions with the ``query'' prompt and passages with the ``document'' prompt, and rank passages by cosine similarity, with inputs of up to 512 tokens.
Retrieved text should be checked before an answer reaches a user.

\section{Conclusion}

One epoch on \NSetTotal{} pairs, mostly generated Uzbek questions grounded in source passages, raised EmbeddingGemma-300M's Uzbek Belebele recall@1 from \BaseBelUzRone{} to \FtBelUzRone{} and brought it within a point of the released multilingual-e5-large-instruct on Wikipedia questions written by our own generator.
Of \NMtebModels{} models with a published MTEB score on the same test, \NMtebAbove{} score higher at recall@1 (\NMtebAboveNdcg{} on nDCG@10), among them at least \NMtebAboveSmall{} open models of up to \SmallCutB{}B parameters, so the model is not the strongest small Uzbek embedder; our scores of three released models are within \MtebMaxDiff{} points of their published results.
Among \NUzSpecific{} Uzbek embedders shared by others that we scored ourselves, ours is ahead of \NUzSpecificBelow{} at recall@1 and behind two, one of them e5-uz-v3, a smaller E5-base model that scores \OursVsDovudEfiveRoneAbs{} points higher.
The model also raises Kazakh and Kyrgyz Belebele scores.
The missing evaluations are questions written by Uzbek speakers about real documents, and any test in Cyrillic Uzbek.

\section*{Limitations}

\paragraph{Generated test questions.}
The Wikipedia questions were written by language models of the same family as the training questions, on held-out articles, so their scores are upper bounds; the contrast with Belebele in this report is consistent with such a set hiding a gap of about ten points, though the two tests also differ in domain.
Belebele is independent, but it consists of reading-comprehension questions about short news and travel texts, not the questions people ask a search system, and it is fully parallel across languages.

\paragraph{Scripts.}
\NWikiUzLat{} of the \NWikiUzQ{} grounded Wikipedia questions and all Belebele Uzbek questions are in Latin script, so retrieval in Cyrillic Uzbek, and across scripts, is untested.
We did not count the script of the training pairs; we only know the script mix of the passage pool.

\paragraph{Statistics.}
The intervals are per-model bootstrap intervals for recall@10 that resample questions only; we have no paired tests and no intervals for recall@1.
The model was trained once, with one seed, so differences of about a point at recall@1 should not be read either way.

\paragraph{Scope.}
Other models enter through their published MTEB scores, which come from several MTEB versions; we rescored only three released models, none of them a large model, and we cannot rule out that some published models saw Belebele-like data in training. We scored the Uzbek embedders shared by others in a separate run on a different GPU; three earlier-scored models reproduce within \ColabMaxAnchorDiff{} points, so differences of that size between the two runs are not meaningful. Each was used as its card prescribes, and another prompt choice could change its score. Our search for such models was by name and tag on Hugging Face and may have missed some.
The negatives were mined with the released BGE-M3, which is also one of our comparison models, and the questions were checked by a model of the generator's family.
We tested retrieval only, with inputs of up to 512 tokens, in bfloat16 scoring, and report no latency: the timing in our result files was measured on shared, busy cards.

\section*{Use of AI Assistants}

We used AI assistants (Anthropic Claude models) to write data-processing, training and analysis scripts, to search for and check references, and to draft parts of the text.
The training and Wikipedia test questions were generated by our own language models, as described in Section~\ref{sec:data}.
The authors designed the study, ran the training, checked every number against the recorded files, and take full responsibility for the content.
Every number in this report is generated by a script from logged files, and each reference was checked against its arXiv, ACL Anthology or DOI record.
AI assistants are not authors.

\section*{Acknowledgements}

We thank NVIDIA for access to the NVIDIA Inception programme, through which the training compute for this work was provided.

\bibliography{refs}

\begin{thebibliography}{43}
\providecommand{\natexlab}[1]{#1}

\bibitem[{Aslanta{\c{s}} and Gungor(2026)}]{aslantas2026idiom}
G{\"o}zde Aslanta{\c{s}} and Tunga Gungor. 2026.
\newblock \href {https://aclanthology.org/2026.sigturk-1.4/} {{A Unified Turkic
  Idiom Understanding Benchmark: Idiom Detection and Semantic Retrieval Across
  Five Turkic Languages}}.
\newblock In \emph{Proceedings of the Second Workshop on Natural Language
  Processing for Turkic Languages (SIGTURK 2026)}, pages 38--51, Rabat,
  Morocco. Association for Computational Linguistics.

\bibitem[{Bandarkar et~al.(2024)Bandarkar, Liang, Muller, Artetxe, Shukla,
  Husa, Goyal, Krishnan, Zettlemoyer, and Khabsa}]{bandarkar2024belebele}
Lucas Bandarkar, Davis Liang, Benjamin Muller, Mikel Artetxe, Satya~Narayan
  Shukla, Donald Husa, Naman Goyal, Abhinandan Krishnan, Luke Zettlemoyer, and
  Madian Khabsa. 2024.
\newblock \href {https://doi.org/10.18653/v1/2024.acl-long.44} {The belebele
  benchmark: a parallel reading comprehension dataset in 122 language
  variants}.
\newblock In \emph{Proceedings of the 62nd Annual Meeting of the {A}ssociation
  for {C}omputational {L}inguistics (Volume 1: Long Papers)}, pages 749--775,
  Bangkok, Thailand. Association for Computational Linguistics.

\bibitem[{Bobojonova and Ochilov(2022)}]{bobojonova2022madrasahs}
Feruza~Khayatovna Bobojonova and Alisher~Tulisuglu Ochilov. 2022.
\newblock \href {https://doi.org/10.9756/INTJECSE/V14I6.122} {Madrasahs in
  {Bukhara} emirate}.
\newblock \emph{International Journal of Early Childhood Special Education},
  14(6).

\bibitem[{Bonifacio et~al.(2022)Bonifacio, Abonizio, Fadaee, and
  Nogueira}]{bonifacio2022inpars}
Luiz Bonifacio, Hugo Abonizio, Marzieh Fadaee, and Rodrigo Nogueira. 2022.
\newblock \href {https://arxiv.org/abs/2202.05144} {{InPars: Data Augmentation
  for Information Retrieval using Large Language Models}}.
\newblock arXiv:2202.05144.
\newblock \emph{Preprint}, arXiv:2202.05144.

\bibitem[{Chen et~al.(2024)Chen, Xiao, Zhang, Luo, Lian, and
  Liu}]{chen2024bgem3}
Jianlyu Chen, Shitao Xiao, Peitian Zhang, Kun Luo, Defu Lian, and Zheng Liu.
  2024.
\newblock \href {https://doi.org/10.18653/v1/2024.findings-acl.137}
  {{M3-Embedding: Multi-Linguality, Multi-Functionality, Multi-Granularity Text
  Embeddings Through Self-Knowledge Distillation}}.
\newblock In \emph{Findings of the Association for Computational Linguistics:
  ACL 2024}, pages 2318--2335, Bangkok, Thailand. Association for Computational
  Linguistics.
\newblock ArXiv:2402.03216.

\bibitem[{Conneau et~al.(2020)Conneau, Khandelwal, Goyal, Chaudhary, Wenzek,
  Guzm{\'a}n, Grave, Ott, Zettlemoyer, and Stoyanov}]{conneau2020unsupervised}
Alexis Conneau, Kartikay Khandelwal, Naman Goyal, Vishrav Chaudhary, Guillaume
  Wenzek, Francisco Guzm{\'a}n, Edouard Grave, Myle Ott, Luke Zettlemoyer, and
  Veselin Stoyanov. 2020.
\newblock \href {https://doi.org/10.18653/v1/2020.acl-main.747} {Unsupervised
  cross-lingual representation learning at scale}.
\newblock In \emph{Proceedings of the 58th Annual Meeting of the {A}ssociation
  for {C}omputational {L}inguistics}, pages 8440--8451, Online. Association for
  Computational Linguistics.

\bibitem[{Dai et~al.(2022)Dai, Zhao, Ma, Luan, Ni, Lu, Bakalov, Guu, Hall, and
  Chang}]{dai2022promptagator}
Zhuyun Dai, Vincent~Y. Zhao, Ji~Ma, Yi~Luan, Jianmo Ni, Jing Lu, Anton Bakalov,
  Kelvin Guu, Keith~B. Hall, and Ming-Wei Chang. 2022.
\newblock \href {https://arxiv.org/abs/2209.11755} {{Promptagator: Few-shot
  Dense Retrieval From 8 Examples}}.
\newblock arXiv:2209.11755.
\newblock \emph{Preprint}, arXiv:2209.11755.

\bibitem[{Danielyan et~al.(2026)Danielyan, Avetisyan, and
  Davtyan}]{danielyan2026uzbek}
Tatul Danielyan, Mariam Avetisyan, and Hrant Davtyan. 2026.
\newblock \href {https://arxiv.org/abs/2608.29284} {Cloud and on-premises
  deployment of uzbek legal rag via targeted retriever fine-tuning}.
\newblock \emph{Preprint}, arXiv:2608.29284.

\bibitem[{Enevoldsen et~al.(2025)Enevoldsen, Chung, Kerboua, Kardos, Mathur,
  Stap, Gala, Siblini, Krzemi{\'n}ski, Winata, Sturua, Utpala, Ciancone,
  Schaeffer, Sequeira, Misra, Dhakal, Rystr{\o}m, Solomatin
  et~al.}]{enevoldsen2025mmteb}
Kenneth Enevoldsen, Isaac Chung, Imene Kerboua, M{\'a}rton Kardos, Ashwin
  Mathur, David Stap, Jay Gala, Wissam Siblini, Dominik Krzemi{\'n}ski,
  Genta~Indra Winata, Saba Sturua, Saiteja Utpala, Mathieu Ciancone, Marion
  Schaeffer, Gabriel Sequeira, Diganta Misra, Shreeya Dhakal, Jonathan
  Rystr{\o}m, Roman Solomatin, et~al. 2025.
\newblock \href {https://arxiv.org/abs/2502.13595} {{MMTEB: Massive
  Multilingual Text Embedding Benchmark}}.
\newblock arXiv:2502.13595.
\newblock \emph{Preprint}, arXiv:2502.13595.

\bibitem[{Ferh{\^a}d{\^i}(1992)}]{ferhadi1992bidil}
Abd{\"u}lgaf{\^u}r~Rev{\^a}n Ferh{\^a}d{\^i}. 1992.
\newblock \href {https://islamansiklopedisi.org.tr/bidil} {B{\^i}dil}.
\newblock In \emph{T{\"u}rkiye Diyanet Vakf{\i} {\.I}slam Ans{\i}klopedisi},
  volume~6. T{\"u}rkiye Diyanet Vakf{\i}, Istanbul.

\bibitem[{Gao et~al.(2021)Gao, Zhang, Han, and Callan}]{gao2021gradcache}
Luyu Gao, Yunyi Zhang, Jiawei Han, and Jamie Callan. 2021.
\newblock \href {https://arxiv.org/abs/2101.06983} {{Scaling Deep Contrastive
  Learning Batch Size under Memory Limited Setup}}.
\newblock arXiv:2101.06983.
\newblock \emph{Preprint}, arXiv:2101.06983.

\bibitem[{{Gemma Team} et~al.(2025){Gemma Team}, Kamath, Ferret, Pathak
  et~al.}]{gemmateam2025gemma3}
{Gemma Team}, Aishwarya Kamath, Johan Ferret, Shreya Pathak, et~al. 2025.
\newblock \href {https://arxiv.org/abs/2503.19786} {{Gemma 3 Technical
  Report}}.
\newblock \emph{Preprint}, arXiv:2503.19786.

\bibitem[{Green(2019)}]{green2019persianate}
Nile Green, editor. 2019.
\newblock \href {https://doi.org/10.1525/luminos.64} {\emph{The {Persianate}
  World: The Frontiers of a {Eurasian} Lingua Franca}}.
\newblock University of California Press, Oakland, CA.

\bibitem[{Hammarstr{\"o}m et~al.(2025)Hammarstr{\"o}m, Forkel, Haspelmath, and
  Bank}]{glottolog}
Harald Hammarstr{\"o}m, Robert Forkel, Martin Haspelmath, and Sebastian Bank.
  2025.
\newblock \href {https://glottolog.org} {Glottolog 5.3}.
\newblock Max Planck Institute for Evolutionary Anthropology. Languoids
  taji1245, uzbe1247, kaza1248, kirg1245.
\newblock Accessed 2026-11-08.

\bibitem[{Henderson et~al.(2017)Henderson, Al-Rfou, Strope, Sung, Lukacs, Guo,
  Kumar, Miklos, and Kurzweil}]{henderson2017smartreply}
Matthew Henderson, Rami Al-Rfou, Brian Strope, Yun-hsuan Sung, Laszlo Lukacs,
  Ruiqi Guo, Sanjiv Kumar, Balint Miklos, and Ray Kurzweil. 2017.
\newblock \href {https://arxiv.org/abs/1705.00652} {{Efficient Natural Language
  Response Suggestion for Smart Reply}}.
\newblock arXiv:1705.00652.
\newblock \emph{Preprint}, arXiv:1705.00652.

\bibitem[{Ido(2014)}]{ido2014bukharan}
Shinji Ido. 2014.
\newblock \href {https://doi.org/10.1017/S002510031300011X} {Illustrations of
  the {IPA}: {Bukharan Tajik}}.
\newblock \emph{Journal of the International Phonetic Association}, 44(1).

\bibitem[{Khalid(1998)}]{khalid1998politics}
Adeeb Khalid. 1998.
\newblock \emph{The Politics of Muslim Cultural Reform: Jadidism in {Central
  Asia}}.
\newblock University of California Press, Berkeley.

\bibitem[{Khalid(2015)}]{khalid2015making}
Adeeb Khalid. 2015.
\newblock \emph{Making {Uzbekistan}: Nation, Empire, and Revolution in the
  Early {USSR}}.
\newblock Cornell University Press, Ithaca, NY.

\bibitem[{Koziyeva(2022)}]{koziyeva2022anthroponyms}
Iqbol~Komiljonovna Koziyeva. 2022.
\newblock \href
  {https://uniwork.buxdu.uz/resurs/12796_1_63F0E02F84C3595483015FEDDADCA811401E5390.pdf}
  {Etymological peculiarities of anthroponyms in {Uzbek} and {Russian}
  languages}.
\newblock \emph{European Journal of Business Startups and Open Society}, 2(5).

\bibitem[{Kuriyozov et~al.(2023)Kuriyozov, Salaev, Matlatipov, and
  Matlatipov}]{kuriyozov2023text}
Elmurod Kuriyozov, Ulugbek Salaev, Sanatbek Matlatipov, and Gayrat Matlatipov.
  2023.
\newblock \href {https://arxiv.org/abs/2302.14494} {{Text classification
  dataset and analysis for Uzbek language}}.
\newblock \emph{Preprint}, arXiv:2302.14494.

\bibitem[{Kwiatkowski et~al.(2019)Kwiatkowski, Palomaki, Redfield, Collins,
  Parikh, Alberti, Epstein, Polosukhin, Devlin, Lee, Toutanova, Jones, Kelcey,
  Chang, Dai, Uszkoreit, Le, and Petrov}]{kwiatkowski2019nq}
Tom Kwiatkowski, Jennimaria Palomaki, Olivia Redfield, Michael Collins, Ankur
  Parikh, Chris Alberti, Danielle Epstein, Illia Polosukhin, Jacob Devlin,
  Kenton Lee, Kristina Toutanova, Llion Jones, Matthew Kelcey, Ming-Wei Chang,
  Andrew~M. Dai, Jakob Uszkoreit, Quoc Le, and Slav Petrov. 2019.
\newblock \href {https://doi.org/10.1162/tacl_a_00276} {{Natural Questions: A
  Benchmark for Question Answering Research}}.
\newblock \emph{Transactions of the Association for Computational Linguistics},
  7:452--466.

\bibitem[{Mansurov and Mansurov(2021{\natexlab{a}})}]{mansurov2021uzbek}
B.~Mansurov and A.~Mansurov. 2021{\natexlab{a}}.
\newblock \href {https://arxiv.org/abs/2101.05162} {Uzbek
  cyrillic-latin-cyrillic machine transliteration}.
\newblock \emph{Preprint}, arXiv:2101.05162.

\bibitem[{Mansurov and Mansurov(2021{\natexlab{b}})}]{mansurov2021uzbert}
B.~Mansurov and A.~Mansurov. 2021{\natexlab{b}}.
\newblock \href {https://arxiv.org/abs/2108.09814} {{UzBERT: pretraining a BERT
  model for Uzbek}}.
\newblock \emph{Preprint}, arXiv:2108.09814.

\bibitem[{Merchant et~al.(2025)Merchant, Ramarao, and
  Tang}]{merchant2025connecting}
Rayyan Merchant, Akhilesh~Kakolu Ramarao, and Kevin Tang. 2025.
\newblock \href {https://arxiv.org/abs/2502.20047} {Connecting the
  persian-speaking world through transliteration}.
\newblock \emph{Preprint}, arXiv:2502.20047.

\bibitem[{Moreira et~al.(2024)Moreira, Osmulski, Xu, Ak, Schifferer, and
  Oldridge}]{moreira2024nvretriever}
Gabriel de Souza~P. Moreira, Radek Osmulski, Mengyao Xu, Ronay Ak, Benedikt
  Schifferer, and Even Oldridge. 2024.
\newblock \href {https://arxiv.org/abs/2407.15831} {{NV-Retriever: Improving
  text embedding models with effective hard-negative mining}}.
\newblock arXiv:2407.15831.
\newblock \emph{Preprint}, arXiv:2407.15831.

\bibitem[{Muennighoff et~al.(2023)Muennighoff, Tazi, Magne, and
  Reimers}]{muennighoff2023mteb}
Niklas Muennighoff, Nouamane Tazi, Loic Magne, and Nils Reimers. 2023.
\newblock \href {https://doi.org/10.18653/v1/2023.eacl-main.148} {{MTEB:
  Massive Text Embedding Benchmark}}.
\newblock In \emph{Proceedings of the 17th Conference of the European Chapter
  of the Association for Computational Linguistics}, pages 2014--2037,
  Dubrovnik, Croatia. Association for Computational Linguistics.

\bibitem[{Rahmani et~al.(2024)Rahmani, Craswell, Yilmaz, Mitra, and
  Campos}]{rahmani2024synthetic}
Hossein~A. Rahmani, Nick Craswell, Emine Yilmaz, Bhaskar Mitra, and Daniel
  Campos. 2024.
\newblock \href {https://arxiv.org/abs/2405.07767} {{Synthetic Test Collections
  for Retrieval Evaluation}}.
\newblock arXiv:2405.07767.
\newblock \emph{Preprint}, arXiv:2405.07767.

\bibitem[{Rahmani et~al.(2025)Rahmani, Ramineni, Yilmaz, Craswell, and
  Mitra}]{rahmani2025bias}
Hossein~A. Rahmani, Varsha Ramineni, Emine Yilmaz, Nick Craswell, and Bhaskar
  Mitra. 2025.
\newblock \href {https://arxiv.org/abs/2506.10301} {{Towards Understanding Bias
  in Synthetic Data for Evaluation}}.
\newblock arXiv:2506.10301.
\newblock \emph{Preprint}, arXiv:2506.10301.

\bibitem[{Reimers and Gurevych(2019)}]{reimers2019sbert}
Nils Reimers and Iryna Gurevych. 2019.
\newblock \href {https://doi.org/10.18653/v1/D19-1410} {{Sentence-BERT:
  Sentence Embeddings using Siamese BERT-Networks}}.
\newblock In \emph{Proceedings of the 2019 Conference on Empirical Methods in
  Natural Language Processing and the 9th International Joint Conference on
  Natural Language Processing (EMNLP-IJCNLP)}, pages 3982--3992, Hong Kong,
  China. Association for Computational Linguistics.

\bibitem[{Rosenfeld(1996)}]{rosenfeld1996week}
Boris Rosenfeld. 1996.
\newblock \href {https://dergipark.org.tr/en/pub/erdem/article/549385} {The
  history of the seven-day week}.
\newblock \emph{Erdem}, 9(26).

\bibitem[{Saidzoda et~al.(2026{\natexlab{a}})Saidzoda, Abdusalomzoda,
  Abdullozoda, Jalilov, Bobokhon, and Shokanuly}]{saidzoda2026gemmakk}
Tohir Saidzoda, Madina Abdusalomzoda, Abubakr Abdullozoda, Amin Jalilov, Faroiz
  Bobokhon, and Aibek Shokanuly. 2026{\natexlab{a}}.
\newblock \href {https://arxiv.org/abs/2611.16399}
  {{Saidzoda-Kazakh-EmbeddingGemma-300M: How Far One Epoch of Generated
  Questions Takes a Small Kazakh Embedder}}.
\newblock \emph{Preprint}, arXiv:2611.16399.

\bibitem[{Saidzoda et~al.(2026{\natexlab{b}})Saidzoda, Abdusalomzoda, Rajabov,
  Ikromov, Giyosiev, Abdullozoda, Jalilov, Kishvarov, Sharipov, and
  Shodyeva}]{saidzoda2026qwen3}
Tohir Saidzoda, Madina Abdusalomzoda, Nasimjon Rajabov, Akhrorkhon Ikromov,
  Komron Giyosiev, Abubakr Abdullozoda, Amin Jalilov, Jonibek Kishvarov,
  Rahmonali Sharipov, and Mariyamkhon Shodyeva. 2026{\natexlab{b}}.
\newblock \href {https://arxiv.org/abs/2611.06062} {{Adapting Qwen3 to Tajik
  from 0.6B to 8B: Lower Text Loss Did Not Mean Better Understanding}}.
\newblock \emph{Preprint}, arXiv:2611.06062.

\bibitem[{Saidzoda et~al.(2026{\natexlab{c}})Saidzoda, Maxudov, Karimov,
  Abdullozoda, Jalilov, Kishvarov, Sharipov, and
  Shodyeva}]{saidzoda2026gemmaca}
Tohir Saidzoda, Nekruz Maxudov, Bedil Karimov, Abubakr Abdullozoda, Amin
  Jalilov, Jonibek Kishvarov, Rahmonali Sharipov, and Mariyamkhon Shodyeva.
  2026{\natexlab{c}}.
\newblock \href {https://arxiv.org/abs/2611.11471}
  {{Saidzoda-CA-EmbeddingGemma-300M: One Small Embedder for Tajik, Kazakh,
  Uzbek and Kyrgyz}}.
\newblock \emph{Preprint}, arXiv:2611.11471.

\bibitem[{Saidzoda et~al.(2026{\natexlab{d}})Saidzoda, Maxudov, Karimov,
  Abdullozoda, Jalilov, Kishvarov, Sharipov, and Shodyeva}]{saidzoda2026e5}
Tohir Saidzoda, Nekruz Maxudov, Bedil Karimov, Abubakr Abdullozoda, Amin
  Jalilov, Jonibek Kishvarov, Rahmonali Sharipov, and Mariyamkhon Shodyeva.
  2026{\natexlab{d}}.
\newblock \href {https://arxiv.org/abs/2611.00592} {{Saidzoda-Tajik-E5-Large:
  Fine-Tuning a 560M Embedder for Tajik Retrieval}}.
\newblock \emph{Preprint}, arXiv:2611.00592.

\bibitem[{Saidzoda et~al.(2026{\natexlab{e}})Saidzoda, Maxudov, Karimov,
  Abdullozoda, Jalilov, Kishvarov, Sharipov, and
  Shodyeva}]{saidzoda2026gemmatg}
Tohir Saidzoda, Nekruz Maxudov, Bedil Karimov, Abubakr Abdullozoda, Amin
  Jalilov, Jonibek Kishvarov, Rahmonali Sharipov, and Mariyamkhon Shodyeva.
  2026{\natexlab{e}}.
\newblock \href {https://arxiv.org/abs/2611.11243}
  {{Saidzoda-Tajik-EmbeddingGemma-300M: Knowing Every Letter Is Not Reading
  Tajik}}.
\newblock \emph{Preprint}, arXiv:2611.11243.

\bibitem[{Saidzoda et~al.(2026{\natexlab{f}})Saidzoda, Maxudov, Karimov,
  Abdullozoda, Jalilov, Kishvarov, Sharipov, and Shodyeva}]{saidzoda2026lfm}
Tohir Saidzoda, Nekruz Maxudov, Bedil Karimov, Abubakr Abdullozoda, Amin
  Jalilov, Jonibek Kishvarov, Rahmonali Sharipov, and Mariyamkhon Shodyeva.
  2026{\natexlab{f}}.
\newblock \href {https://arxiv.org/abs/2610.41576} {{Saidzoda-Tajik-LFM-2.6B:
  Adapting a 2.6B Hybrid Model to Tajik Tool Calling, and What Continued
  Pretraining Takes Away}}.
\newblock \emph{Preprint}, arXiv:2610.41576.

\bibitem[{Salaev et~al.(2022)Salaev, Kuriyozov, and
  G{\'o}mez-Rodr{\'i}guez}]{salaev2022machine}
Ulugbek Salaev, Elmurod Kuriyozov, and Carlos G{\'o}mez-Rodr{\'i}guez. 2022.
\newblock \href {https://arxiv.org/abs/2205.09578} {A machine transliteration
  tool between uzbek alphabets}.
\newblock \emph{Preprint}, arXiv:2205.09578.

\bibitem[{Thakur et~al.(2024)Thakur, Ni, Hernandez~Abrego, Wieting, Lin, and
  Cer}]{thakur2024swimir}
Nandan Thakur, Jianmo Ni, Gustavo Hernandez~Abrego, John Wieting, Jimmy Lin,
  and Daniel Cer. 2024.
\newblock \href {https://doi.org/10.18653/v1/2024.naacl-long.426} {{Leveraging
  LLMs for Synthesizing Training Data Across Many Languages in Multilingual
  Dense Retrieval}}.
\newblock In \emph{Proceedings of the 2024 Conference of the North American
  Chapter of the Association for Computational Linguistics: Human Language
  Technologies (Volume 1: Long Papers)}, pages 7699--7724, Mexico City, Mexico.
  Association for Computational Linguistics.

\bibitem[{Veitsman and Hartmann(2025)}]{veitsman2025recent}
Yana Veitsman and Mareike Hartmann. 2025.
\newblock \href {https://arxiv.org/abs/2407.05006} {Recent advancements and
  challenges of turkic central asian language processing}.
\newblock In \emph{Proceedings of the First Workshop on Language Models for
  Low-Resource Languages (LoResLM 2025)}, pages 309--324.

\bibitem[{Vera et~al.(2025)Vera, Dua, Zhang, Salz, Mullins, Panyam, Smoot,
  Naim, Zou, Chen, Cer, Lisak, Choi, Gonzalez, Sanseviero, Cameron, Ballantyne,
  Black, Chen, Wang, Li, Martins, Lee, Sherwood, Ji, Wu, Zheng, Singh, Sharma,
  Sreepathihalli, Jain, Elarabawy, Co, Doumanoglou, Samari, Hora, Potetz, Kim,
  Alfonseca, Moiseev, Han, Gomez, Abrego, Zhang, Hui, Han, Gill, Chen, Chen,
  Shanbhogue, Boratko, Suganthan, Duddu, Mariserla, Ariafar, Zhang, Zhang,
  Baumgartner, Goenka, Qiu, Dabral, Walker, Rao, Khawaja, Zhou, Ren, Xia, Chen,
  Chen, Dong, Ding, Visin, Liu, Zhang, Kenealy, Casbon, Kumar, Mesnard,
  Gleicher, Brick, Lacombe, Roberts, Yin, Sung, Hoffmann, Warkentin, Joulin,
  Duerig, and Seyedhosseini}]{vera2025embeddinggemma}
Henrique~Schechter Vera, Sahil Dua, Biao Zhang, Daniel Salz, Ryan Mullins,
  Sindhu~Raghuram Panyam, Sara Smoot, Iftekhar Naim, Joe Zou, Feiyang Chen,
  Daniel Cer, Alice Lisak, Min Choi, Lucas Gonzalez, Omar Sanseviero, Glenn
  Cameron, Ian Ballantyne, Kat Black, Kaifeng Chen, and 70 others. 2025.
\newblock \href {https://arxiv.org/abs/2509.20354} {{EmbeddingGemma: Powerful
  and Lightweight Text Representations}}.
\newblock arXiv:2509.20354.
\newblock \emph{Preprint}, arXiv:2509.20354.

\bibitem[{Wang et~al.(2022)Wang, Thakur, Reimers, and Gurevych}]{wang2022gpl}
Kexin Wang, Nandan Thakur, Nils Reimers, and Iryna Gurevych. 2022.
\newblock \href {https://doi.org/10.18653/v1/2022.naacl-main.168} {{GPL:
  Generative Pseudo Labeling for Unsupervised Domain Adaptation of Dense
  Retrieval}}.
\newblock In \emph{Proceedings of the 2022 Conference of the North American
  Chapter of the Association for Computational Linguistics: Human Language
  Technologies}, pages 2345--2360, Seattle, United States. Association for
  Computational Linguistics.
\newblock ArXiv:2112.07577.

\bibitem[{Wang et~al.(2024)Wang, Yang, Huang, Yang, Majumder, and
  Wei}]{wang2024me5}
Liang Wang, Nan Yang, Xiaolong Huang, Linjun Yang, Rangan Majumder, and Furu
  Wei. 2024.
\newblock \href {https://arxiv.org/abs/2402.05672} {{Multilingual E5 Text
  Embeddings: A Technical Report}}.
\newblock arXiv:2402.05672.
\newblock \emph{Preprint}, arXiv:2402.05672.

\bibitem[{Zhang et~al.(2023)Zhang, Thakur, Ogundepo, Kamalloo, Alfonso-Hermelo,
  Li, Liu, Rezagholizadeh, and Lin}]{zhang2023miracl}
Xinyu Zhang, Nandan Thakur, Odunayo Ogundepo, Ehsan Kamalloo, David
  Alfonso-Hermelo, Xiaoguang Li, Qun Liu, Mehdi Rezagholizadeh, and Jimmy Lin.
  2023.
\newblock \href {https://doi.org/10.1162/tacl_a_00595} {{MIRACL: A Multilingual
  Retrieval Dataset Covering 18 Diverse Languages}}.
\newblock \emph{Transactions of the Association for Computational Linguistics},
  11:1114--1131.

\end{thebibliography}
\bibliographystyle{acl_natbib}

\appendix
\section{Example Test Questions}
\begin{table*}[t]\centering\small
\begin{tabular}{p{0.5\textwidth}p{0.42\textwidth}}
\toprule
Question & English gloss \\
\midrule
NGC 4760 qaysi yulduz turkumida joylashgan va qanday tipli galaktika hisoblanadi? & In which constellation is NGC 4760 located, and what type of galaxy is it? \\
Pol Genri Dyuks qayerda va qachon tavallud topgan? & Where and when was Paul Henry Dukes born? \\
\bottomrule
\end{tabular}
\caption{Example questions from the Uzbek Wikipedia set with grounded questions, exactly as written by the generator. The English glosses are ours.}
\label{tab:examples}
\end{table*}

\end{document}